\documentclass[runningheads]{llncs}
\usepackage{graphicx}
\usepackage{amsmath,amssymb}
\usepackage{booktabs}
\usepackage[a4paper,textwidth=122mm,textheight=193mm,centering]{geometry}
\usepackage[hidelinks]{hyperref}
\hypersetup{pdftitle={Monocular Driver Warnings on Embedded Hardware},pdfauthor={Deepak Ghimire}}
\begin{document}
\pagestyle{headings}
\mainmatter
\title{Monocular Driver Warnings on Embedded Hardware}
\titlerunning{Monocular Driver Warnings on Embedded Hardware}
\author{Deepak Ghimire}
\authorrunning{D. Ghimire}
\institute{Korea Electronics Technology Institute (KETI)\\
25 Saenari-ro, Bundang-gu, Seongnam-si, Gyeonggi-do 13509, Republic of Korea\\
\email{deepak@keti.re.kr}}
\maketitle
\begin{abstract}
A forward-facing camera provides three driver-assistance cues: short range to a lead vehicle, lateral lane drift, and departure of a stopped vehicle ahead. The system combines a vehicle cascade, lane geometry and roadside optical flow. To reduce processing cost, the embedded implementation restricts resizing and scale search and overlaps decoding with analysis. On four daylight road videos (2,958 frames), the Raspberry Pi 3 Model B+ processes 14.0--24.0 frames/s including decoding, a 1.90--2.11$\times$ gain over the reference implementation. All four reference proximity warnings overlap optimized warnings on the highway clip. A controlled departure test produces one notification 1.22~s after imposed motion begins. A separate lane check finds a 151-pixel error in an accepted boundary. Code and evaluation logs are available at \url{https://github.com/ghimiredhikura/monocular-driver-warnings}.
\end{abstract}

\section{Introduction}
At a traffic light an opening gap can mean that the vehicle ahead has started moving or that the camera vehicle is rolling backwards. On a highway the same camera must estimate proximity and lateral position, even when the lead vehicle briefly obscures a lane marking. Each warning therefore requires both an image measurement and a rule for when to trust it.

\begin{figure}[!t]
\centering
\includegraphics[width=\linewidth]{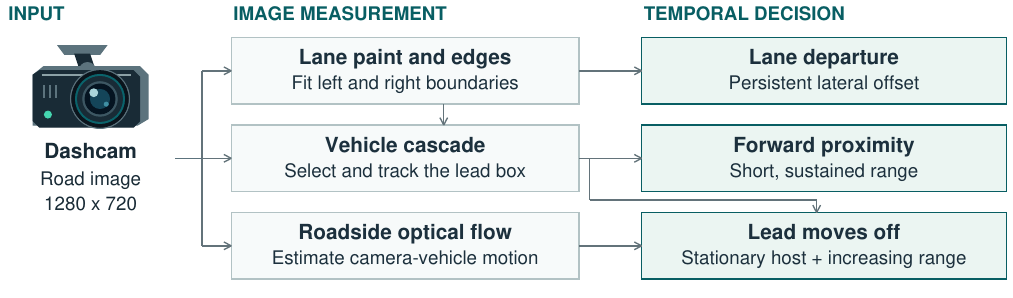}
\caption{An embedded dashcam processes each road image to produce three warnings. The lane estimate constrains lead-vehicle selection. The departure decision combines lead range with an independent estimate of host motion.}
\label{fig:pipeline}
\end{figure}

The 2017--2018 embedded design targets dashcams and Android phones. Figure~\ref{fig:pipeline} shows how three warning functions share measurements. Lane boundaries help select the vehicle directly ahead. Its apparent width provides a range estimate. Roadside motion gives an independent indication of whether the camera vehicle, referred to as the host vehicle, is stationary.

\begin{figure}[tb]
\centering
\includegraphics[width=.485\linewidth,height=33mm,keepaspectratio]{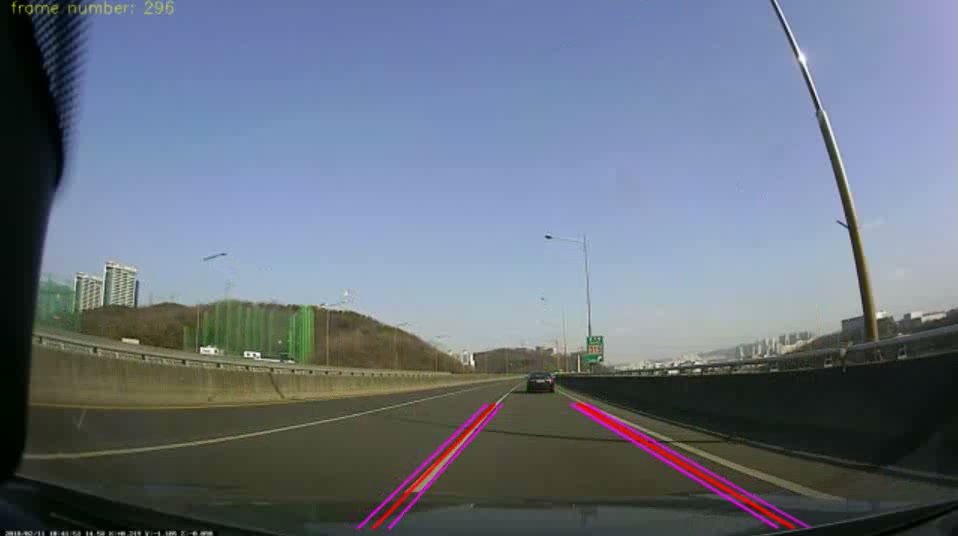}\hfill
\includegraphics[width=.485\linewidth,height=33mm,keepaspectratio]{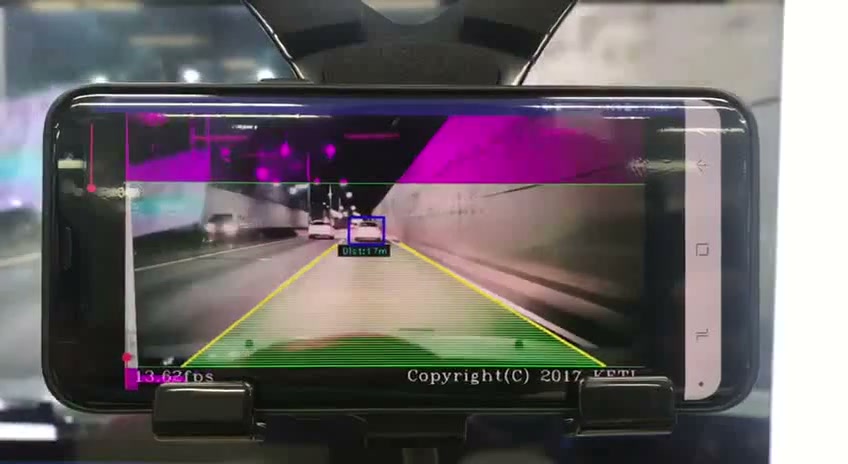}
\caption{Highway demonstration (left) and the system running on a Galaxy S8+ handset in 2017 (right). The overlays identify the lane and the vehicle ahead in the camera view.}
\label{fig:deployment}
\end{figure}

The system shares camera measurements across three temporal decisions. The evaluation asks whether a lower-cost implementation preserves the warning intervals of the reference implementation, and whether an available lane estimate actually follows the visible marking. Figure~\ref{fig:deployment} illustrates the road display and handset deployment.

\clearpage

\section{Related work}
Bertozzi and Broggi integrate lane and obstacle processing on a dedicated stereo platform in GOLD~\cite{gold}. Their design treats the camera arrangement and the available parallel hardware as part of the perception problem. A monocular dashcam has a different constraint: horizontal image position supplies a useful lane cue, but apparent size alone gives only a camera-dependent approximation of distance. Sivaraman and Trivedi distinguish vehicle detection, temporal tracking and behaviour analysis in their survey~\cite{survey}. This distinction matters here because a change in the detected box can otherwise become a spurious warning.

Aly~\cite{aly} fits lane curves in a top-view road image. The present system estimates two boundaries in a short image strip, where a straight-line approximation permits a smaller search. The vehicle branch uses the boosted cascade of Viola and Jones~\cite{cascade} to reject unlikely windows early. The lane branch combines Canny edges~\cite{canny} with the polar Hough transform~\cite{hough}. Jeong et al.~\cite{jeong} investigate rear-lamp cues for forward-vehicle detection at night. Ghimire et al.~\cite{crossroad} track road users at an intersection by background subtraction. A moving camera cannot assume a stationary background. Here, trackable roadside corners~\cite{shi} provide evidence of host motion, and the vehicle detector operates on daytime appearance.

\section{Warning pipeline}
The processing image has width 1,280 and height 720 pixels. All image-space coordinates and calibrations below refer to this size unless stated otherwise. Vehicle and lane measurements use distinct search regions. Each warning maintains its own temporal state, allowing, for example, a valid close-lead indication while the lane estimate is unavailable.

\subsection{Lead vehicle and proximity}
A 20-stage Haar cascade searches a greyscale window of $450\times255$ pixels starting at $(440,350)$. This window covers 12.5\% of the frame. Successive detection scales differ by a factor of 1.2, and the grouping threshold is four neighbours. A triangle with vertices $(369,610)$, $(656,404)$ and $(996,610)$ approximates the forward corridor of the calibrated camera. Coordinates are measured from the upper left, with $x$ increasing to the right and $y$ downwards.

A candidate needs more than 15\% of its area inside the triangle. For a near-field box with lower edge between rows 440 and 590, two valid lane boundaries add a lateral check: the box centre must fall between the estimated boundaries, allowing 12\% of its width on either side. The widest accepted box becomes the lead candidate. This choice is sensitive to vehicle class and yaw; it can favour a wide vehicle even when another vehicle is closer.

For box width $w$ in pixels, the empirical calibration is
\begin{equation}
 \widehat d(w)=3466\,w^{-1.381}\quad\mathrm{m}.
 \label{eq:range}
\end{equation}
For small perturbations, relative range error is $-1.381$ times relative width error. Width is smoothed with a 0.10~s time constant while consecutive boxes have intersection over union above 0.35. The warning engages after 0.15~s below 8~m and clears at 8.5~m or on track loss. Equation~\ref{eq:range} estimates proximity; a time-to-collision model would also require closing speed.

\subsection{Lane boundaries and lateral offset}
The lane estimator takes a horizontal strip covering columns 250--1049 and rows 422--565. Thresholds in hue, saturation and value retain white, yellow and blue paint. Canny edges enter a half-resolution polar Hough transform. The left and right searches meet at the calibrated column 656. Each side admits a separate range of line normals, so a near-horizontal vehicle edge contributes little to the lane estimate.

Candidates are projected to rows 422 and 565. A line must pass near the vanishing region and intersect paint edges on six sampled rows. Compatible intercepts vote for a boundary, with preference for the recent estimate. Endpoints use a 0.12~s filter and expire after 0.25~s without support. The near-row separation must lie between 235 and 750 pixels.

\begin{figure}[tb]
\centering
\includegraphics[width=.98\linewidth]{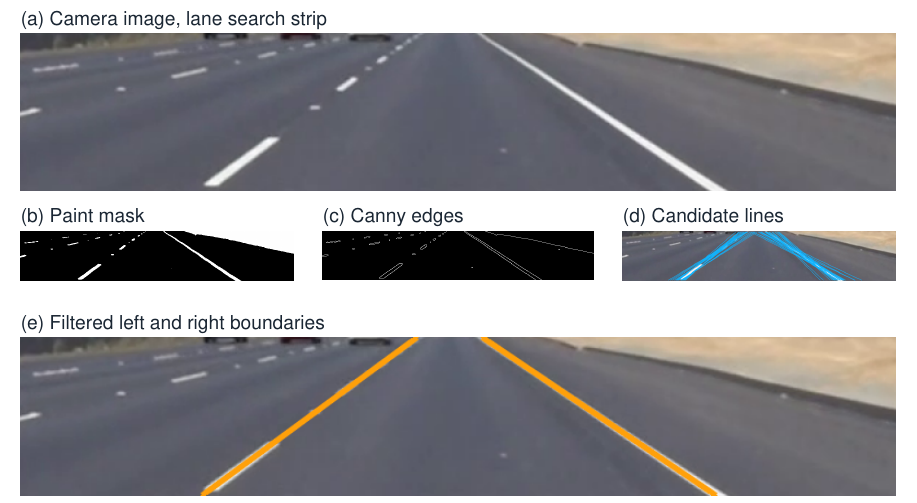}
\caption{Lane extraction on frame 45 (1.76~s) of the \emph{solidWhiteRight} sequence~\cite{udacity}. Compare the dashed left marking and solid right marking in (a) with the fitted boundaries in (e). The left estimate bridges the gaps between dashes. Panels (b)--(d) show the paint mask, edges and supported line candidates for the same frame. The signed lane offset is $-0.045$.}
\label{fig:lane-stages}
\end{figure}

Figure~\ref{fig:lane-stages} shows the intermediate measurements on a frame from the \emph{solidWhiteRight} road sequence.

\begin{figure}[tb]
\centering
\includegraphics[width=.72\linewidth]{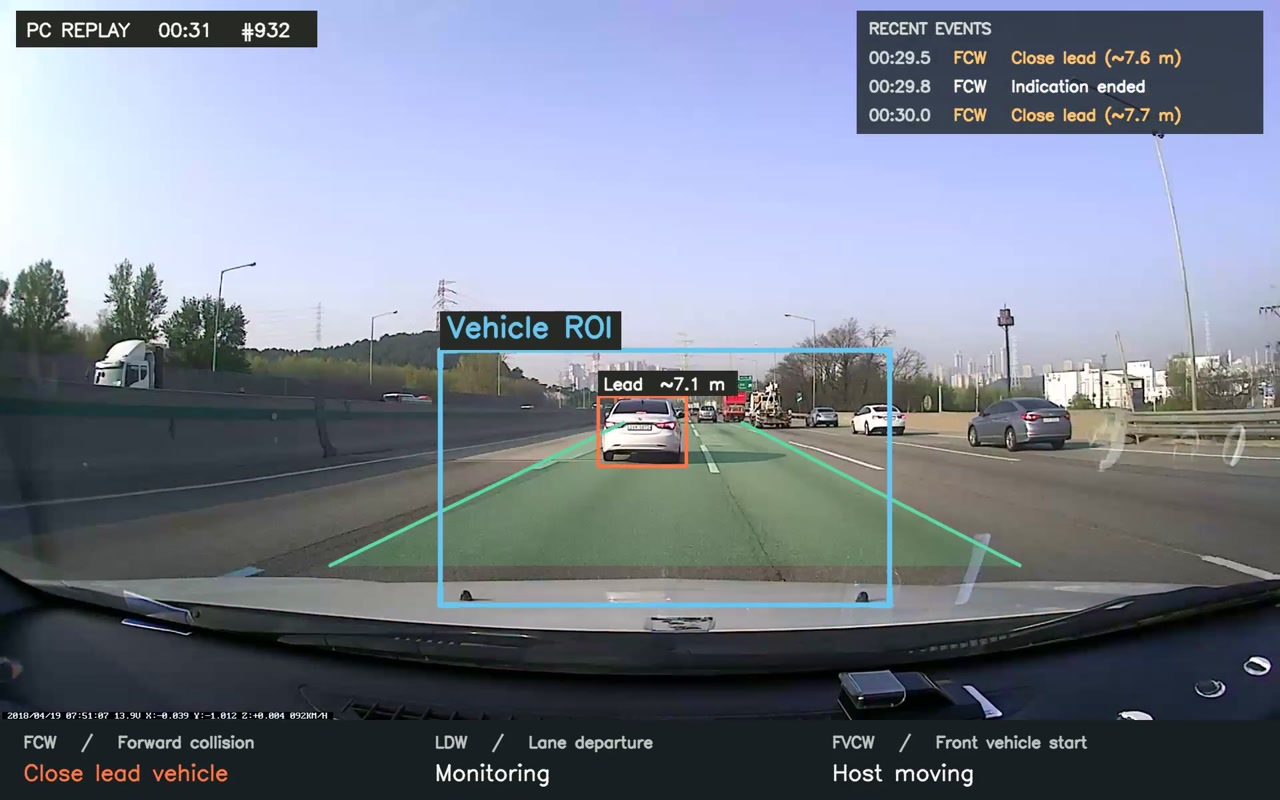}
\caption{Desktop replay of the highway input at approximately 31~s. The blue frame bounds the vehicle search. Green shading follows the accepted lane boundaries. A box around the lead car carries the estimated range. The timestamped log retains recent transitions while the lower strip shows current states.}
\label{fig:replay}
\end{figure}

Let $x_L$ and $x_R$ be the two boundary positions at row 565. The signed position of the image centre within the estimated lane is
\begin{equation}
 e=\frac{2x_c-x_L-x_R}{x_R-x_L},\qquad x_c=640 .
 \label{eq:offset}
\end{equation}
Zero denotes the lane centre. Values below $-0.55$ or above $0.55$ for 0.25~s trigger a left or right indication. The threshold measures displacement as a fraction of the estimated half-width. It does not measure wheel-to-line clearance. A display hold of up to 0.65~s makes short events visible, but loss of a valid lane pair clears the indication immediately. The same validity gate controls the shaded lane in Fig.~\ref{fig:replay}.

\subsection{Departure of a stopped lead vehicle}
A lead vehicle that shrinks in the image can indicate that the gap is opening. The same observation occurs if the camera vehicle reverses or if a detector switches targets. The departure signal therefore requires evidence for a stationary host and continuity of the lead box before accumulating evidence of departure.

The motion estimator measures peripheral motion on a $320\times180$ grayscale image at intervals of at least 0.15~s. Two roadside patches exclude the central lead vehicle and the hood. Pyramidal Lucas--Kanade flow~\cite{lk} tracks up to 80 corners. At least twelve accepted tracks are required. A median image speed below 2.4 pixels/s indicates a stationary host; above 4.5 pixels/s it indicates motion. Intermediate speeds and insufficient texture yield an unknown state. These thresholds use the reduced image coordinates.

With a stationary host and a continuous lead, the system arms after a range below 14~m remains within 0.65~m of its reference $d_0$ for 1.2~s. Once armed, departure requires
\begin{equation}
 \widehat d(t)-d_0>\max(1.4~\mathrm{m},\,0.17d_0)
 \label{eq:start}
\end{equation}
for at least 0.30~s. The signal fires once per tracked stop. Host motion, uncertain host motion or a target discontinuity disarms the test. Thus a fast-moving adjacent vehicle can corrupt a roadside motion estimate and suppress a real departure; an image with insufficient texture also yields no notification.

\section{Implementation and evaluation protocol}
\paragraph{Implementation and inputs.}
The experimental C++17 implementation uses Visual Studio 2022 and OpenCV 4.0.1 on the desktop. All reported timings come from these replay experiments; the 2017 handset recording illustrates the earlier deployment. The classifier, camera geometry and warning thresholds remain fixed for every test. The principal sequence contains 1,805 frames of a $1920\times1080$ highway drive from April 2018 (60.13~s). Three additional sequences form the complete public Udacity lane-finding test set~\cite{udacity}: \emph{solidWhiteRight}, \emph{solidYellowLeft} and \emph{challenge}. All three run at 25 frames/s. Each sequence starts with empty tracker state. The clips test transfer without camera recalibration. None has independently measured hazard times or vehicle ranges.

\paragraph{Measurements.}
Lane availability is the fraction of frames with two accepted boundaries. A warning episode is a contiguous run of active frames. To assess localisation separately, five frames per public clip are sampled at 10, 30, 50, 70 and 90\% of its length. At row 565 the reference is the midpoint of the solid stripe, measured from its visible pixels in a visually selected window. The stripe is white on the right in the first clip and yellow on the left in the other two. Absolute horizontal error is measured in the processing image. This check samples one boundary at one height.

The desktop reference runs on a Core i9-11900K. The ARM platform is a Raspberry Pi 3 Model B+ (rev.~1.3; four cores, 1.4~GHz maximum), running 64-bit Debian~13, GCC~14.2 (\texttt{-O2}) and OpenCV~4.10. Both use a four-thread OpenCV limit. The highway input retains its 1080p H.264 encoding; the three public clips use lossless FFV1 copies. A file-throughput measurement includes decoding, resizing and all three warning decisions. The timer excludes model loading, file opening, display and CSV export. Warning timers advance in source-video time.

\paragraph{Embedded execution.}
A profile of the first 120 highway frames attributes 47.5~ms per frame to the cascade and 33.0~ms per frame to resizing. The optimized build resizes the $804\times260$ region enclosing both searches on frames between host-motion updates. Full-frame resizing is retained for optical flow and when crop boundaries do not align with source pixels. A full vehicle search runs every 0.12~s or on the next frame thereafter. Between searches, a tracked lead is re-detected over widths from 70 to 140\% of its preceding width. Without a lead, acquisition waits for the next full search. A bounded queue overlaps decoding with analysis and preserves every frame in sequence. Each clip starts with a new tracker.

\begin{figure}[tb]
\centering
\includegraphics[width=.63\linewidth]{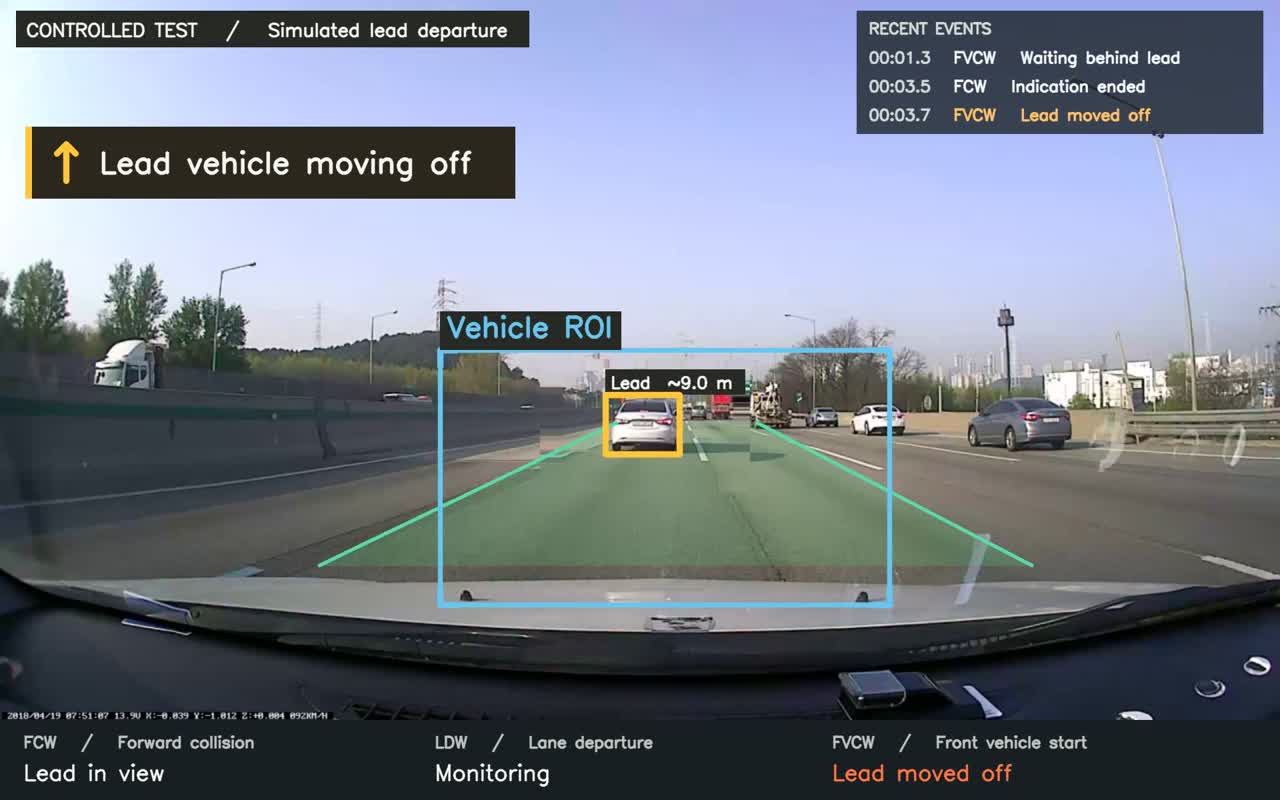}
\caption{Controlled departure test at 4.0~s. The roadside stays fixed while the lead-car region shrinks. The banner and highlighted vehicle show that the system has confirmed departure. The visible scale change is imposed for this test.}
\label{fig:fixture}
\end{figure}

\paragraph{Comparison and controlled departure.}
A framewise baseline uses the same vehicle cascade and triangular search region. It removes nested boxes and reports a short range whenever any accepted box gives $\widehat d<8$~m. The full system selects one lead vehicle and adds lane constraints, temporal filtering and separate onset and clearance thresholds. For the departure test, a seven-second sequence at 25 frames/s holds highway frame 932 fixed and scales the lead-car region towards the vanishing point. Its scale decreases from 1.00 to 0.77 between 2.50 and 4.50~s. All three branches process the resulting images (Fig.~\ref{fig:fixture}).

\section{Results}
\begin{figure}[tb]
\centering
\includegraphics[width=\linewidth]{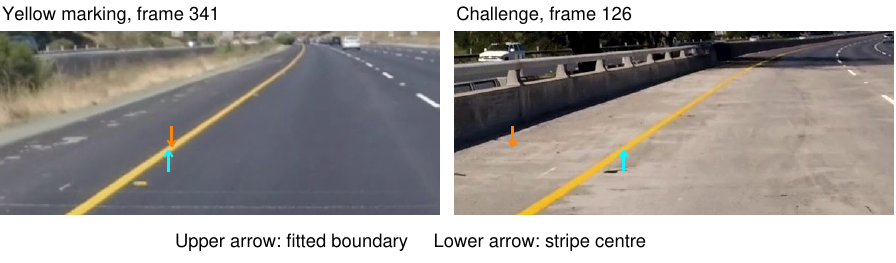}
\caption{Lane localisation at row 565 on two public road frames~\cite{udacity}. Each arrow pair compares the estimate with the centre of the visible yellow stripe. On the pale pavement at right, the estimate falls well to the left of the marking.}
\label{fig:check}
\end{figure}

\paragraph{Performance across road sequences.}
Table~\ref{tab:results} covers 2,958 road frames. The system returns two boundaries throughout the white- and yellow-marking clips and in 239 of 251 challenge frames. At frame 126 of the challenge clip the visible yellow stripe is centred near column 422, while the estimated left boundary lies at column 270. Across the five sampled frames, the median and maximum absolute errors are 4.9 and 151.4 pixels on this clip. They are 2.3 and 4.0 pixels on the white-marking clip and 4.6 and 5.2 pixels on the yellow-marking clip. Figure~\ref{fig:check} compares a close fit with the largest observed discrepancy.

\begin{table}[tb]
\centering
\caption{Continuous road-video evaluation with fixed parameters. Pair counts frames with two accepted lane boundaries. FCW and LDW count frames with active proximity and lane warnings. Time is the desktop processing cost per frame.}
\label{tab:results}
\small
\renewcommand{\arraystretch}{1.26}
\setlength{\tabcolsep}{3pt}
\begin{tabular*}{\linewidth}{@{\extracolsep{\fill}}lrrrrrr@{}}
\toprule
 & \multicolumn{4}{c}{Frame counts} & \multicolumn{2}{c}{Processing (ms)}\\
\cmidrule(lr){2-5}\cmidrule(l){6-7}
Sequence & Total & Pair & FCW & LDW & Median & 95th pct.\\
\midrule
April highway & 1,805 & 1,799 & 489 & 2 & 11.7 & 14.7\\
White marking & 221 & 221 & 0 & 0 & 8.6 & 10.8\\
Yellow marking & 681 & 681 & 0 & 0 & 8.7 & 11.7\\
Challenge & 251 & 239 & 0 & 0 & 8.8 & 11.7\\
\bottomrule
\end{tabular*}
\end{table}

\paragraph{Embedded throughput and agreement.}
Table~\ref{tab:pi} pools frames and elapsed time across two passes per configuration. The intermediate crop/search mode uses sequential decoding and one pass. A file checksum briefly overlapped the first reference highway pass. The repeat used the optimized executable in reference mode. The governor remained on demand; electrical power was not measured.

\begin{table}[tb]
\centering
\caption{Raspberry Pi 3 Model B+ video throughput, in frames/s. Ref. uses the full calculation. Crop/search applies spatial and scale restrictions; queued also overlaps decoding. Gain compares queued with Ref.}
\label{tab:pi}
\small
\renewcommand{\arraystretch}{1.26}
\begin{tabular*}{\linewidth}{@{\extracolsep{\fill}}lrrrr@{}}
\toprule
Sequence & Ref. & Crop/search & Queued & Gain\\
\midrule
April highway & 7.2 & 10.9 & 14.0 & 1.94$\times$\\
White marking & 11.4 & 20.6 & 24.0 & 2.11$\times$\\
Yellow marking & 11.2 & 19.6 & 22.7 & 2.02$\times$\\
Challenge & 9.9 & 16.2 & 18.8 & 1.90$\times$\\
\bottomrule
\end{tabular*}
\end{table}

On the highway clip, the ARM reference raises a proximity warning in 496 frames and the optimized implementation in 493. Their active-frame intersection over union is 491/498 (98.6\%). Each of the four reference intervals overlaps one optimized interval. The largest onset shift is 2 frames (67~ms of video time). Both modes agree on lane availability in all 2,958 frames. The number of highway frames with an accepted lead falls from 1,328 to 1,292. Neither ARM mode raises a lateral warning on that clip; the desktop gives a two-frame indication. These comparisons use reference outputs as a consistency check; independent event labels are needed to measure detection accuracy.

During the two queued passes the recorded SoC temperature ranges from 65.5 to 80.6~$^\circ$C. The soft temperature limit is active in 77 of 82 five-second samples.

The firmware reports an active frequency cap in 5 samples. Run order and thermal state were not controlled.

Average throughput stays below the 25--30 frames/s source rates on all four road clips. File throughput does not measure camera-to-warning latency.

Across the two queued highway passes the median analysis time is 62.5~ms per frame and the 95th percentile is 127.1~ms per frame, excluding decoding. The largest between-pass throughput difference over the four road clips is 0.6 frames/s.

On the desktop highway run, the framewise baseline accepts a vehicle in 1,336 frames and finds a range below 8~m in 460. The temporal system selects a lead in 1,327 frames and warns in 489. Hysteresis allows the warning to persist above the entry threshold.

\begin{figure}[tb]
\centering
\includegraphics[width=\linewidth]{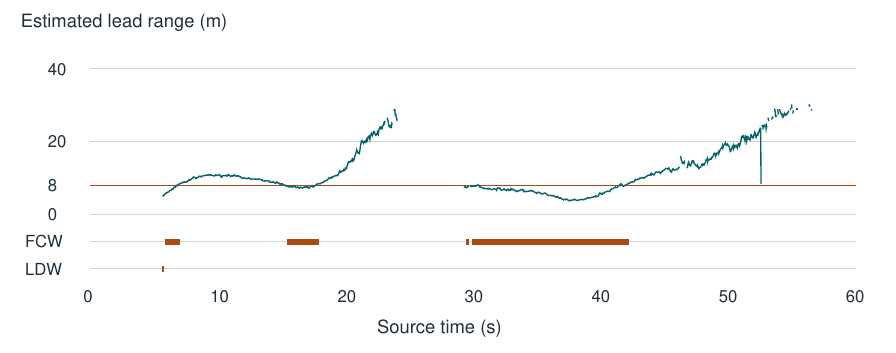}
\caption{Highway replay plotted from the frame log. Breaks in the range trace indicate missing lead observations. The horizontal rule marks the 8~m entry threshold; the two strips show active warning intervals. Range is clipped at 40~m for display. The two-frame lane indication is widened to a visible tick.}
\label{fig:trace}
\end{figure}

\paragraph{Four highway proximity intervals.}
The desktop warning first activates at 5.90~s. The longest interval lasts 370 frames (12.33~s). Six inactive frames separate it from a nine-frame indication immediately beforehand (Fig.~\ref{fig:trace}). The exposure time and the number of indications describe different properties of the output.

\begin{figure}[tb]
\centering
\includegraphics[width=.91\linewidth]{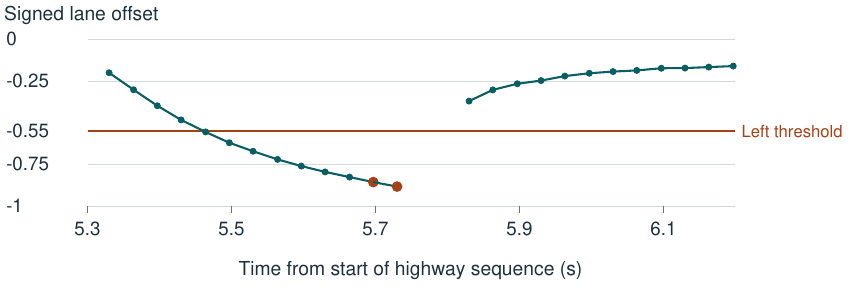}
\caption{Signed lane offset around the highway warning. Each point is one frame. The horizontal line marks the left threshold and the two orange points show the active indication. The gap represents two frames with insufficient lane evidence.}
\label{fig:offset-detail}
\end{figure}

\paragraph{A two-frame lane indication.}
At 5.46~s the desktop offset falls below $-0.55$. After temporal confirmation, two frames carry a left warning. Loss of both-boundary support clears the warning before the next valid offset ($-0.369$ at 5.83~s). Figure~\ref{fig:offset-detail} shows the gap.

\paragraph{Departure signal.}
The desktop classifies the host as moving in 1,780 highway frames and uncertain in 25; the departure signal never arms. On the controlled input, the desktop and both ARM modes each issue one notification at 3.72~s. The 1.22~s interval from imposed motion onset includes range change, filtering and confirmation. It measures response in video time for this prescribed motion.

\section{Discussion and limitations}
The three functions share a camera and several failure modes. An incorrect lane boundary can reject the true lead vehicle. Vehicle width affects both the absolute range estimate and the change in range used at a stop. A different camera mount therefore requires new search-region and distance calibration.

Four daylight drives cover limited traffic and lighting conditions. Range error and false alarms per hour require independent distances and hazard labels. Queue tests should include host creep, adjacent vehicles and changes of lead vehicle. Handset latency, energy use and night-time performance require separate measurements.

\section{Conclusion}
One road camera supplies three warnings with shared geometry and independent temporal tests. Reducing the scale search and overlapping decoding improve measured ARM throughput by 1.90--2.11$\times$. A reduced search can change which vehicle is selected, even with the same warning thresholds. The remaining validation priorities are independently labelled hazards, curved or poorly marked roads, and naturally occurring queue departures.

\end{document}